\RequirePackage[T1]{fontenc}
\documentclass[preprint,11pt,authoryear,nopreprintline]{elsarticle}
\usepackage{amsmath,amssymb,booktabs,float,graphicx,microtype}
\usepackage[hidelinks]{hyperref}
\hypersetup{pdftitle={How Scoring Choices Affect Model Comparisons in Cross-Lingual Legal Document Classification},pdfauthor={Yunsong Hong, Yiheng Yang, Pinyi Li}}
\newcommand{\AbstractResults}{For the fixed heads, target-language mean R-precision rose from 33.47\% to 44.87\% (+11.40 percentage points, joint 95\% interval 9.11 to 13.44). Document ordering within each language and topic was invariant to the score transformation. For fixed three-label output on Polish laws, the Qwen micro-\(F_1\) gap (rank~64 minus rank~16) shifted from \(-5.46\) to \(+4.15\) percentage points after alignment, reversing the two configurations' order. In the full candidate set, multilingual E5 had the highest point estimates on both legal metrics in both target languages under raw and aligned scoring. On held-out natural language inference, the two Qwen configurations kept the same ordering under the prespecified calibration test, while refitting the classifier reversed the SmolLM3 ordering under raw scoring.}

\begin{document}
\begin{frontmatter}
\title{How Scoring Choices Affect Model Comparisons in Cross-Lingual Legal Document Classification}

\author[usyd]{Yunsong Hong\corref{corresponding}}
\ead{yhon7822@uni.sydney.edu.au}
\author[usyd]{Yiheng Yang\fnref{equal}}
\author[usyd]{Pinyi Li\fnref{equal}}
\affiliation[usyd]{organization={The University of Sydney},
  city={Sydney}, state={NSW}, postcode={2006}, country={Australia}}
\cortext[corresponding]{Corresponding author.}
\fntext[equal]{Yiheng Yang and Pinyi Li contributed equally as second authors.}

\begin{abstract}
Cross-lingual topic assignment allows a document service trained in one language to index texts written in another. We test how scoring rules affect model comparisons on matched English, German, and Polish versions of 600 European Union laws. For each of two backbones, we compare two low-rank adaptation configurations selected on English development data under equal search budgets. We examine fixed and refitted English heads and estimate label offsets on 128 separate, unlabeled parallel laws. \AbstractResults{} The results identify which model comparisons depend on the output rule, the classifier head, and the available calibration texts.
\end{abstract}

\end{frontmatter}
\thispagestyle{plain}

\section{Introduction}

Multilingual legal collections assign shared topic labels to documents so that users can browse, filter, and retrieve laws across languages. In a common configuration, a service learns from labeled documents in English and must use the same set of topics for new German or Polish documents. A document's output is an ordered list of topics. That list depends on the backbone, the classifier trained on its representations, and the rule used to compare scores across topics. When a model is adapted on English legal text, changes in any one of these parts can affect which model a practitioner would select for use in another language.

Parallel versions of European Union law offer a way to study this dependence. Each version refers to the same legal act and has the same labels from the EuroVoc multilingual thesaurus. Holding the act and labels fixed restricts variation in the comparison to its language version and the prediction pipeline. The MultiEURLEX benchmark was designed for multilingual, multilabel evaluation with chronologically separated data \citep{chalkidis2021}. We use it to separate changes in the order of topics \emph{for a document} from changes in the order of documents \emph{for a topic}. Both orders matter to information services. The first guides annotation and browsing. The second affects which documents a system retrieves for a particular topic.

We estimate the change from label-wise score alignment at fixed weights, then examine whether the winning source-selected configuration depends on the scoring rule or the English head. We evaluate both a retrospective ranking metric and a fixed three-label policy that can be applied before the reference labels are known. The candidate set includes the unadapted backbones and an English-supervised multilingual encoder. A separate sentence-pair task diagnoses how the law-trained checkpoints behave when read out with an English classifier for a different task.

\section{Related work}

\paragraph{Cross-lingual evaluation for information processing.}
\citet{chalkidis2021} evaluated multilingual transfer on European Union legislation and showed that model and adaptation choices can alter a target-language result. \citet{zhao2026} improved transfer by distinguishing language-invariant and language-specific representations. \citet{wang2026fact} studied variation across languages in fact checking with large language models and evaluated different stages of the prediction pipeline. The present study isolates the stage from scores to labels within the same set of translations and measures how changing that stage affects a comparison between fixed adaptation checkpoints.

\paragraph{Adaptation and scoring.}
Low-rank adaptation (LoRA) constrains weight updates to products of trainable low-rank factors \citep{hu2022}. Its behavior depends on the training objective and available data \citep{biderman2024}. The direction and magnitude of measured transfer can vary across tasks and languages \citep{dymkiewicz2026}. Language-specific centering and translation of representation means have been studied as ways to change how multilingual representations encode language information \citep{libovicky2020,chang2022}. Related work studies how the reliability of predictive confidence transfers across languages \citep{jiang2022,huang2026}. Here, we use mean shifts as an evaluation control and measure their effect on the ordering of topics and the comparison of already trained configurations. Multilingual E5 embeddings \citep{wang2024e5} provide an encoder-based pipeline fitted on the same English annotations.

\section{Evaluation design}
\label{sec:design}

\subsection{Legal topic assignment}

We use the 21 first-level EuroVoc topics in MultiEURLEX. We take 512 labeled English laws from its training partition for fitting the topic heads. A further 192 English development laws select adaptation checkpoints. Separate trilingual samples comprise 128 development laws for score alignment and 600 previously unused test laws. Each test law comes from the official chronological test split. Within a law, its versions are aligned by identifier and share the reference topics. Documents have at most 1,100 document tokens and 1,408 prompt tokens under both backbone tokenizers in all three languages. The length filter keeps complete texts and defines the population of cases for the study. We exclude all previously evaluated law IDs and reject exact normalized duplicates and English word five-gram Jaccard overlap at or above 0.8 with previously used texts or texts already selected. The sample manifest gives the identifiers and rejection counts.

\subsection{Equal-budget selection of adaptation checkpoints}

The two backbones are Qwen2.5-1.5B-Instruct \citep{qwen2025} and SmolLM3-3B \citep{bakouch2025}. For each backbone and LoRA rank \(r\in\{16,64\}\), we test learning rates \(10^{-5}\), \(3\times10^{-5}\), and \(10^{-4}\). Each trial uses AdamW with zero weight decay, 128 steps at batch size two, a LoRA scaling factor of two, and seed 20261130. The same 256 English laws appear in the same order within a backbone, for 211,072 Qwen or 253,765 SmolLM3 nonpadding prompt tokens. LoRA modifies attention and feedforward projections. Trainable parameters number 18.46 and 73.86 million for Qwen and 30.23 and 120.91 million for SmolLM3 at the two ranks. The base weights use bfloat16 and adapter factors use float32. The \(10^{-4}\) checkpoints reuse pilot training runs with matching data, order, and budget. The base-model English head serves two roles. It supplies the fixed squared-error training objective on the topic labels, and it scores all candidate checkpoints on the 192 English development laws. At each rank, the checkpoint with highest development mean R-precision is selected, with ties resolved toward the lower learning rate. The equal budget covers the number of candidate rates, training steps, and data exposure. In the results, a rank label refers to the configuration selected at that rank, including its selected learning rate.

\subsection{Fixed and refitted English heads}

Let \(h_\theta(x_{i\ell})\) denote the final prompt-position representation for document \(i\) in language \(\ell\). The prompt contains the intact law and an English instruction listing all 21 topics. We use each backbone's native chat template. For topic \(j\), the classifier yields
\begin{equation}
  s_{i\ell j}=w_j^{\mathsf T}h_\theta(x_{i\ell})+b_j .
  \label{eq:readout}
\end{equation}
The fixed head is fitted using the original backbone's English representations. It is applied unchanged to both adapted endpoints of that backbone. The refitted head uses the same training documents and objective with representations from each endpoint. We center the features by the training mean and scale them by their pooled training standard deviation, with ridge penalty 100 in the standardized space. These two heads represent the choices of retaining an existing classifier or fitting it again when source labels are available.

\subsection{Score alignment}

For a chosen head and checkpoint, estimate the means \(\mu_{\ell j}\) and variances \(\sigma_{\ell j}^2\) of its classifier scores on unlabeled development texts. Estimate the paired English--target covariance \(c_{\ell j}\) using matching language versions. The target-language scores become
\begin{equation}
  s'_{i\ell j}=\mu_{\mathrm{en},j}+a_{\ell j}(s_{i\ell j}-\mu_{\ell j}) .
  \label{eq:alignment}
\end{equation}
Our primary comparison is mean alignment, \(a_{\ell j}=1\), against the raw scores. For a linear head \(s=Wh+b\), let \(\bar h_{\ell}\) be the mean representation on the calibration panel in language \(\ell\). Mean alignment has the exact form
\begin{equation}
  s'_{i\ell} = W\bigl(h_\theta(x_{i\ell})+\bar h_{\mathrm{en}}-\bar h_{\ell}\bigr)+b .
  \label{eq:translation}
\end{equation}
Thus the transformation is a translation of representations under a fixed head, or a language-specific adjustment of its intercepts. Mean alignment and moment matching use marginal statistics, with parallel laws controlling which acts contribute to the two estimates. The paired linear adjustment uses the cross-language covariance directly. The moment and paired slopes are respectively \(\sigma_{\mathrm{en},j}/\sigma_{\ell j}\) and \((1+c_{\ell j}/\sigma_{\ell j}^{2})/2\), clipped to \([0.25,4]\). A target variance at or below \(10^{-16}\) gives unit slope. An English-only control shifts each mean score to the observed frequency of the label on the English calibration set and applies the offset to all languages.

Equation~\eqref{eq:alignment} preserves the order of documents within each language and topic, so AUROC for that language and topic is invariant. Different offsets across topics can change which topics rank highest for a document. Different offsets across languages can also change document order when a single index pools languages under one topic. A document's top-\(k\) topic set is guaranteed to survive a change in additive offset from \(\delta\) to \(\widetilde\delta\) if its gap between positions \(k\) and \(k+1\) exceeds \(\max_j e_j-\min_j e_j\), where \(e=\widetilde\delta-\delta\).

We use two exploratory checks on calibration sensitivity. The first compares the first 32 calibration laws in the fixed order with all 128 laws. It also draws 300 subsets of 32 English laws, and compares using their target-language counterparts with using 32 different target-language laws from the same panel. The second check holds each SmolLM3 head fixed on the German test laws and adds the difference between the refitted-head and fixed-head score means estimated on the German calibration panel. This intercept-only intervention tests whether matching those means is sufficient to reproduce the observed ordering across the two selected checkpoints.

\subsection{Multilingual encoder comparator}

We use a frozen multilingual E5-base encoder \citep{wang2024e5} with an English ridge classifier and the same source and evaluation laws. The encoder reads all the document text with the E5 query prefix and uses successive nonoverlapping chunks when necessary to stay within its 512-token context. We mean-pool nonpadding token embeddings within a chunk, weight by the number of document tokens in that chunk, and normalize the aggregate embedding. The topic classifier uses the same 512 labeled English laws. We choose from ridge penalties \(1,10,100,1000\) by English development mean R-precision, breaking ties toward the smaller penalty. The test comparison includes raw scores and the same label-wise mean alignment on the same 128 calibration laws. This added comparator was specified after the original legal confirmation. It compares complete pipelines, using the same annotated examples with different modeling and tokenization choices.

\subsection{Readout diagnostic on a separate task}

The Cross-lingual Natural Language Inference (XNLI) benchmark \citep{conneau2018} supplies the same premise and hypothesis in English, German, and French, with three inference labels. We freeze the law-trained endpoints and the unadapted backbones for this task. We fit a fixed English classifier on the base representation and refit it for each adapted representation, using the same 513 labeled pairs from the English XNLI development set. A separate panel of 120 trilingual development pairs estimates the mean offsets. From the official test split we select 600 sentence pairs in 200 premise groups, each with one instance of every label. We exclude every premise containing an item examined in the earlier 512-pair pilot and any English premise that also occurs in development. The sample rule, selected endpoints, and main contrast are locked before scoring the test set. The primary diagnostic is the change in the fixed-head rank contrast for Qwen on German XNLI. French and the second backbone broaden the descriptive comparison.

We use three-way accuracy after choosing the highest score. We report the rank-64 minus rank-16 contrasts and inspect class counts when a change in the classifier or score rule alters the comparison. The same legal-task checkpoints are used throughout, with heads fitted on English inference labels. This design measures how a classifier for natural language inference (NLI) reads those representations.

\subsection{Metrics and uncertainty}

For a document with \(R\) true topics, R-precision is the proportion of those topics recovered in the first \(R\) ranks. Its average across documents is denoted mRP. This offline metric uses the reference label count. We also report micro-\(F_1\) at a fixed output of three topics (\(F_1@3\)), a decision rule that can be applied before the labels are known. Macro AUROC measures within-topic ordering of documents in a single language. The frequency baseline gives every law the same topic order, estimated from English training label counts.

The prespecified primary legal estimate averages the fixed-head mRP change from mean alignment equally across the two backbones, two selected configurations per backbone, and two target languages. Its joint interval resamples test and calibration laws separately, using the same 4,000 paired replicates across candidates. The original practical criterion was a point increase of at least two percentage points with a positive lower endpoint for the joint 95\% interval.

The configuration contrasts, intercept control, and comparisons with E5 were extended during analysis of the archived predictions. They remain conditional on the fitted checkpoints and heads. Each law is paired across candidates. When a contrast estimates an offset, the joint interval resamples the calibration laws as well. For the Qwen Polish sign check we report two marginal 97.5\% intervals per metric, which give a Bonferroni joint coverage target of 95\% for the two signs. XNLI follows the previously specified group bootstrap over whole English premises in the calibration and test panels. Its primary comparison also uses two marginal 97.5\% intervals and a 95\% interval for the change in the configuration gap.

\paragraph{Implementation.}
Backbone adaptation and representation extraction ran locally with MLX on an Apple M5 Max with 64~GiB of unified memory. The additional encoder uses PyTorch and the published checkpoint. OpenAI Codex assisted with experiment scripting and preparation of this manuscript. The analysis is computed from the archived scores and code, using the sample IDs, training options, and checkpoint hashes recorded in the accompanying manifests.

\section{Results}
\subsection{Mean alignment under fixed heads}

On English development data, Qwen ranks 16 and 64 selected \(3\times10^{-5}\) and \(10^{-4}\), respectively. The corresponding SmolLM3 choices were \(10^{-5}\) and \(10^{-5}\). For Qwen rank 16 the best two English validation scores differ by 0.013 points. The rate grid and scores for all twelve trials are saved with the selected checkpoints.

Across eight adapted target-language settings, mean R-precision rose from 33.47\% to 44.87\%. The paired effect was +11.40 points (95\% interval 9.11 to 13.44) after jointly resampling calibration and test laws. This met the prespecified criterion, and the point estimate rose in 7 of the eight settings. Average fixed-three micro-\(F_1\) rose from 32.32\% to 44.44\%. The frequency baseline attained 48.01\%, and the aligned adapter average was -3.57 points (95\% interval -5.61 to -1.93) relative to that baseline. Under either score rule, mean macro AUROC was 62.51\% within language and topic.

\begin{figure}[htbp]
\centering\includegraphics[width=0.72\linewidth]{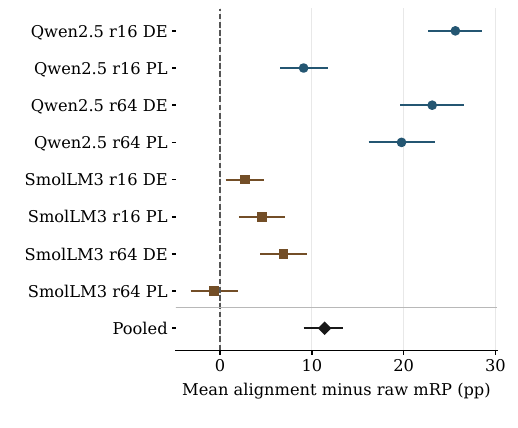}
\caption{Changes in mean R-precision induced by mean alignment with fixed English heads. Per-setting intervals resample test laws. The pooled interval resamples calibration and test laws.}
\label{fig:alignment}
\end{figure}

The English frequency adjustment, moment matching, and paired slopes attained 34.74\%, 46.57\%, and 46.94\% mRP, respectively. Using the first 32 calibration laws yielded 45.36\%, and changed the first three labels for 31.67\% of predictions relative to the 128-law estimate. The score-gap bound held for every prediction it certifies. In the equal-size calibration exploration, the average mRP was 44.58\% with paired texts and 44.38\% with disjoint texts from the same pool. The average across-setting standard deviations across calibration draws were 1.32 and 1.81 points, respectively.

\subsection{Absolute performance with a broader candidate set}

Table~\ref{tab:legal} puts the original backbones, both heads on the adapted checkpoints, and the E5 pipeline on the same label output policy. The E5 readout selected ridge penalty \(1000\), the upper endpoint of its English validation grid. E5 under alignment scored 73.16\% mRP in German and 72.49\% in Polish. It had the highest point estimates on both legal metrics under either common score rule. Allowing the Qwen readout to be refitted narrowed the German gap. Relative to refitted and aligned Qwen rank 64, raw E5 was ahead by +2.12 points (95\% interval -0.31 to 4.63). With both pipelines aligned, the E5 advantage was +4.23 points (95\% interval 1.76 to 6.71). These paired estimates are descriptive comparisons with the stated candidate and calibration resources.

\begin{table}[H]
\centering\small
\setlength{\tabcolsep}{4pt}
\caption{Performance on the same 600 laws. Entries are percentages. Raw scoring requires English supervision only. Aligned scoring additionally uses unlabeled development texts. The frequency order comes from the English training labels.}
\label{tab:legal}
\begin{tabular}{lllrrrr}
\toprule
Candidate & Head & Scores & \multicolumn{2}{c}{German} & \multicolumn{2}{c}{Polish} \\
\cmidrule(lr){4-5}\cmidrule(lr){6-7}
 &  &  & mRP & \(F_1@3\) & mRP & \(F_1@3\) \\
\midrule
Frequency & -- & -- & 43.02 & 48.01 & 43.02 & 48.01 \\
Multilingual E5 & English & Raw & 71.05 & 67.39 & 67.44 & 64.88 \\
 &  & Aligned & 73.16 & 69.69 & 72.49 & 69.47 \\
\midrule
Qwen2.5 base & English & Raw & 18.57 & 17.20 & 38.19 & 38.72 \\
 &  & Aligned & 44.14 & 43.15 & 48.38 & 49.21 \\
\addlinespace[2pt]
Qwen2.5 r16 & Fixed & Raw & 20.05 & 18.19 & 38.59 & 38.23 \\
 &  & Aligned & 45.69 & 45.55 & 47.70 & 49.59 \\
 & Refitted & Raw & 22.91 & 20.48 & 42.34 & 43.80 \\
 &  & Aligned & 45.57 & 45.11 & 41.30 & 42.22 \\
\addlinespace[2pt]
Qwen2.5 r64 & Fixed & Raw & 38.79 & 37.68 & 34.73 & 32.77 \\
 &  & Aligned & 61.91 & 59.97 & 54.51 & 53.74 \\
 & Refitted & Raw & 55.94 & 52.76 & 43.97 & 43.80 \\
 &  & Aligned & 68.93 & 65.43 & 57.87 & 57.73 \\
\midrule
SmolLM3 base & English & Raw & 38.30 & 36.65 & 36.57 & 36.97 \\
 &  & Aligned & 41.31 & 39.43 & 40.39 & 39.10 \\
\addlinespace[2pt]
SmolLM3 r16 & Fixed & Raw & 38.32 & 36.92 & 36.70 & 36.92 \\
 &  & Aligned & 41.00 & 39.65 & 41.30 & 40.14 \\
 & Refitted & Raw & 32.35 & 31.84 & 36.78 & 35.94 \\
 &  & Aligned & 38.33 & 38.67 & 42.08 & 40.69 \\
\addlinespace[2pt]
SmolLM3 r64 & Fixed & Raw & 26.80 & 24.63 & 33.79 & 33.21 \\
 &  & Aligned & 33.73 & 34.19 & 33.14 & 32.66 \\
 & Refitted & Raw & 42.13 & 42.87 & 41.41 & 41.78 \\
 &  & Aligned & 44.73 & 44.24 & 39.23 & 39.65 \\
\bottomrule
\end{tabular}
\end{table}

\subsection{Which configuration leads under a different score rule}

Table~\ref{tab:cases} shows the two legal comparisons that motivate the diagnostic follow-up. For Qwen in Polish, alignment changed the fixed-head mRP gap by +10.67 points (95\% interval 6.08 to 14.04). With a fixed three-label output, the gap changed by +9.61 points (95\% interval 5.87 to 13.39). Both metrics gave marginal intervals entirely below zero for the raw gap and above zero for the aligned gap. Thus the score rule changes the selected candidate when the choice is restricted to these two Qwen configurations. See \ref{sec:label-budget} for the comparison at other output sizes.

For SmolLM3 in German, refitting the English head changed the raw-score mRP gap from -11.52 to +9.78 points. Adjusting only the fixed-head intercepts to match the German calibration means of the refitted head gave a gap of +8.97 points (95\% interval 6.15 to 11.22). This control preserves within-topic document order for each checkpoint. Its result shows that the change in score baselines can reproduce the direction of the head-refitting reversal in this comparison. The full results archive contains the absolute scores for interpreting these two-configuration contrasts.

\begin{table}[htbp]
\centering\small
\setlength{\tabcolsep}{4pt}
\caption{Diagnostic configuration gaps, rank 64 minus rank 16 in percentage points. Qwen Polish shows marginal 97.5\% intervals for each metric. SmolLM3 German shows 95\% intervals. Intervals resample calibration laws whenever an offset is used. The intercept control uses the refitted head's marginal calibration means.}
\label{tab:cases}
\begin{tabular}{lrr}
\toprule
Scores & mRP gap & \(F_1@3\) gap \\
\midrule
\multicolumn{3}{l}{\textit{Qwen Polish}} \\
Fixed, raw & \(-3.86\;[-6.64,-0.98]\) & \(-5.46\;[-8.17,-2.57]\) \\
Fixed, aligned & \(+6.81\;[2.64,9.62]\) & \(+4.15\;[0.93,7.47]\) \\
\multicolumn{3}{l}{\textit{SmolLM3 German}} \\
Fixed, raw & \(-11.52\;[-13.58,-9.46]\) & \(-12.29\;[-14.18,-10.36]\) \\
Fixed, intercept & \(+8.97\;[6.15,11.22]\) & \(+13.60\;[11.12,15.58]\) \\
Refitted, raw & \(+9.78\;[7.56,12.04]\) & \(+11.03\;[8.90,13.23]\) \\
\bottomrule
\end{tabular}
\end{table}

\subsection{Classifier behavior on held-out inference examples}

The prespecified Qwen German comparison favored rank 16 under both scoring rules. The rank-64 minus rank-16 gap was -44.17 points (97.5\% interval -47.83 to -40.33) on raw scores and -44.50 points (97.5\% interval -48.50 to -40.16) after alignment. The shift was -0.33 points (95\% interval -3.17 to 2.83). The fixed head on Qwen rank 64 predicted neutral for all 600 test pairs in each of the three languages, including after mean alignment. Refitting increased its German accuracy, with rank 16 retaining the lead.

For the SmolLM3 German secondary comparison, the raw-score gap changed from -19.33 points (95\% interval -22.00 to -16.67) with the fixed head to +17.83 points (95\% interval 14.17 to 21.50) with the refitted head. The fixed head on rank 64 put all German and French pairs in the contradiction class under raw scoring. On German pairs the refitted raw head achieved 72.00\%. Table~\ref{tab:xnli} reports the absolute accuracies. These observations connect the secondary head effect to prediction concentration on this task.

\begin{table}[htbp]
\centering\small
\caption{German XNLI accuracy on the same 600 sentence pairs. Entries are percentages. The NLI heads use English supervision. Model checkpoints are the configurations selected on the legal task. Per-class predictions and the other languages are in the archive.}
\label{tab:xnli}
\begin{tabular}{llrrrr}
\toprule
Model & Head & \multicolumn{2}{c}{Rank 16} & \multicolumn{2}{c}{Rank 64} \\
\cmidrule(lr){3-4}\cmidrule(lr){5-6}
 &  & Raw & Aligned & Raw & Aligned \\
\midrule
Qwen2.5 & Fixed & 77.50 & 77.83 & 33.33 & 33.33 \\
Qwen2.5 & Refitted & 76.33 & 77.17 & 41.00 & 42.33 \\
SmolLM3 & Fixed & 52.67 & 70.83 & 33.33 & 34.50 \\
SmolLM3 & Refitted & 54.17 & 72.33 & 72.00 & 73.17 \\
\bottomrule
\end{tabular}
\end{table}

\section{Discussion}

\subsection{Comparing document indexing pipelines}

The fixed-head comparison measures compatibility with an existing classifier. In this study that classifier also selected the original checkpoints. Refitting measures a deployment that can fit a fresh English readout using the original source labels. The intercept-only diagnostic indicates how much the ordering depends on the output score baselines under these conditions. Refitting can additionally change document ordering within a topic by changing the score direction in representation space.

For model selection, the output rule and resource assumptions determine which alternatives are comparable. The fixed three-label policy reflects one feasible topic-assignment interface. A service that ranks a single-language collection by a single topic preserves that ranking under the same per-topic score transformation. A mixed-language index requires evaluation on the merged candidate set, with care to handle multiple versions of the same act. A topic-filtering interface that indexes only the top few labels per document can change its candidate set even when the full single-language topic ranking is invariant. The relevant check there is the retrieval performance after candidate filtering.

\subsection{Scope of transfer}

An earlier exploration on 800 English--German laws found that the Qwen contrast varied across three training seeds. At 128 updates, the three raw differences ranged from \(-1.83\) to \(18.53\) points and the aligned differences ranged from \(2.78\) to \(3.89\) points. The confirmation here chose learning rates at one seed and extended the sample to Polish. The initial pilot also examined an English--Italian legal conflict benchmark \citep{italiani2026}. On 124 intact test pairs, the rank-64 advantage of 16.55 points of Italian balanced accuracy using the default equal-score threshold became a rank-64 disadvantage of 13.80 points when English threshold selection and Italian score adjustment were applied together. Those threshold analyses were exploratory. The XNLI diagnosis here tests a fresh set of inference examples using a newly fitted English NLI head and the previously trained legal-task checkpoints.

\subsection{Limitations}

The MultiEURLEX confirmation covers one legal system, 21 coarse topics, and intact texts within the context limits of both decoder tokenizers. The test checks document duplication against earlier selections. The public source texts could also occur in the pretraining corpora. Matched translations control the source act and label set. The disjoint calibration comparison uses different laws within one development pool. Calibration under topic or jurisdiction shift requires separate data. The confirmation uses one seed and a bounded learning-rate grid per configuration. Its bootstrap intervals characterize variation in sampled examples and offset estimates conditional on the selected checkpoints. Evidence about the effect of rank itself would require comparisons holding learning rate fixed and varying the training seed.

\section{Conclusion}

The observed model comparisons depended on the head and score rule, including under a fixed three-label output policy. For source-supervised legal topic assignment, reporting full candidate performance under common resource conditions shows when this sensitivity affects the selected pipeline. The classifier, training configuration, calibration sample, and decision metric together define the comparison.

\appendix
\setcounter{table}{0}
\renewcommand*{\theHtable}{appendix.\arabic{table}}
\section{Sensitivity to the label budget}
\label{sec:label-budget}
We varied the fixed output size from one to six topics per law on the archived Polish Qwen scores. Table~\ref{tab:sensitivity} uses the same paired test-law and calibration-law resamples as the Polish fixed-three comparison in Table~\ref{tab:cases}. The point estimates switch sign at all six budgets. The two marginal intervals lie on opposite sides of zero at output sizes 1, 3 and 4. The sign check is per output size, with the six budgets reported as exploratory sensitivity results.

\begin{table}[H]
\centering\small
\caption{Exploratory Polish micro-\(F_1\) gaps between the two Qwen configurations (rank 64 minus rank 16). Entries are percentage points with marginal 97.5\% intervals. The aligned-score interval also resamples calibration laws.}
\label{tab:sensitivity}
\begin{tabular}{crr}
\toprule
Topics per law & Raw-score gap & Aligned-score gap \\
\midrule
1 & \(-13.08\;[-15.32,-10.87]\) & \(+9.26\;[5.45,13.43]\) \\
2 & \(-1.96\;[-5.10,1.18]\) & \(+7.12\;[3.38,10.00]\) \\
3 & \(-5.46\;[-8.17,-2.57]\) & \(+4.15\;[0.93,7.47]\) \\
4 & \(-2.72\;[-4.84,-0.56]\) & \(+5.26\;[2.11,8.07]\) \\
5 & \(-0.16\;[-2.04,1.72]\) & \(+6.33\;[3.60,8.84]\) \\
6 & \(-0.44\;[-2.13,1.18]\) & \(+4.10\;[2.13,7.11]\) \\
\bottomrule
\end{tabular}
\end{table}

\section*{Data and code availability}

MultiEURLEX, XNLI, and Clash-of-Leges are distributed by their developers \citep{chalkidis2021,conneau2018,italiani2026}. The reproducibility archive prepared for journal review contains the scores, label order, test labels, frequency counts, data and checkpoint digests, and an analysis entry point (\texttt{python reproduce.py}). It produces the central metrics and paired intervals from those inputs with NumPy. The score-level package supports statistical reproduction from the selected checkpoints. The cited releases and the selection records document data and model provenance for rerunning inference.

\section*{Declaration of generative AI and AI-assisted technologies in the manuscript preparation process}

OpenAI Codex was used to assist with drafting, editing, and preparation of the reproducibility materials.

\end{document}